\documentclass[conference]{IEEEtran}

\IEEEoverridecommandlockouts

\usepackage{cite}
\usepackage[T1]{fontenc}
\usepackage[utf8]{inputenc}
\usepackage{amsmath}
\usepackage{amssymb}
\usepackage{graphicx}
\usepackage{booktabs}
\usepackage{xcolor}

\graphicspath{{./figures/}}

\title{Language-Guided Vision-Token Selection for Communication-Efficient Split Inference of Vision-Language-Action Models%
\thanks{This work was supported in part by JST-ALCA-Next Japan Grant Number JPMJAN24F1.}%
}

\author{\IEEEauthorblockN{Takumi Majima and Takayuki Nishio}
\IEEEauthorblockA{\textit{School of Engineering, 
Institute of Science Tokyo}\\
\textit{Tokyo, Japan}\\
Email: \textit{nishio@ict.eng.isct.ac.jp}}
}

\begin{document}

\maketitle

\begin{abstract}

Vision-Language-Action (VLA) models are too large to run continuously on a mobile robot, which makes split inference attractive: the robot keeps the vision encoder and offloads the large language model (LLM) and action head to an edge server. In this split, the vision tokens produced on the robot must be transmitted at every inference, and this traffic hinders split inference. This paper addresses this problem by selecting, before transmission, only the vision tokens relevant to the language instruction the robot already holds, without additional training of the policy. The instruction names the object to manipulate and the target location, so the vision tokens needed for action generation are mainly those of the corresponding regions. We therefore propose a relevance score defined as the cosine similarity between each vision token and the language tokens in the query/key projection space of the first LLM layer, where the LLM relates the instruction to the vision tokens. To reduce the computational overhead of this scoring, only the first-layer head whose scores correlate most strongly with the language-to-vision attention is used, which reduces the robot-side projection cost to that of a single head. On the four LIBERO suites with OpenVLA-OFT, the method retains an average success rate of 79.9\% at 90\% token removal, where random selection succeeds in at most 0.4\% of the episodes. Combined with per-token PCA compression, it reduces the feature payload on LIBERO-Object by more than two orders of magnitude while keeping the success rate close to that without reduction.
\end{abstract}


\section{Introduction}

Vision-Language-Action (VLA) models generate robot actions directly from visual observations and language instructions. They can handle diverse objects, environments, and instructions, which makes them attractive for general-purpose mobile robots. This generality, however, rests on a large vision encoder, a large language model (LLM), and an action head, and running them continuously on a mobile robot is severely constrained by computation, memory, and power.

A promising alternative is split inference, in which the VLA model is divided between the robot and an edge server: the robot runs the vision encoder and the projector and sends their output to the server, which runs the LLM and the action head. This reduces the computational load on the robot and lets several robots share one large server-side model, but the intermediate representation to be transmitted is large: in the configuration studied here, two camera images yield 512 tokens of dimension 4096 at every inference, i.e., 4~MiB in bfloat16. Because a VLA policy processes new observations repeatedly during a task, this representation is transmitted many times rather than once, and communication can become the bottleneck of split VLA inference.

We address this problem with language-guided vision-token selection, in which the robot transmits only the vision tokens relevant to the current instruction. The idea rests on two observations. First, not every visual region contributes equally to a robot instruction: information about the manipulated object, the target location, and the end-effector can be critical, whereas the background and unrelated objects contribute little. Second, since the VLA policy receives a language instruction describing the current task, the robot can estimate before transmission which vision tokens are relevant to the instruction. Each projected vision token thus receives an instruction-relevance score, and only the top-scoring tokens are transmitted.

The idea of reducing vision tokens on the basis of the language instruction has itself been explored to accelerate VLM inference~\cite{xing2025pyramiddrop}. These methods, however, prune at intermediate LLM layers using the attention computed by the LLM, and thus are not directly applicable to split inference, where the token budget is imposed by the communication link before the LLM. In split inference, the score must be computed on the robot from the projector output and the instruction alone, and the retained tokens must be usable by the unmodified server-side policy. To this end, we propose a score that measures relevance in the query/key projection space of a single attention head of the first LLM layer. ComVLA~\cite{liu2026comvla}, conducted in parallel with ours, also selects vision tokens by the instruction in split VLA inference, but it focuses on matching the number of transmitted tokens to the channel capacity and ranks the tokens in the embedding space. We instead focus on which tokens to transmit, measuring relevance in the projection space that the policy's LLM itself uses; the proposed score can serve as the ranker within such a capacity-aligned token budget. To reduce the robot-side computation, we use only the head that correlates most strongly with the language-to-vision attention, so that the robot stores only the key projection matrix of that head; no additional training is needed. Moreover, because selection reduces the number of tokens but not their dimension, we combine it with per-token dimensional compression (PCA) so that the payload shrinks multiplicatively.

The contributions of this paper are threefold.
\begin{itemize}
    \item We propose a training-free language-guided vision-token selection method for split VLA inference whose relevance score is computed in the query/key projection space of the first LLM layer. To reduce the robot-side computation, only the head whose scores correlate most strongly with the language-to-vision attention is used, so the projection cost is that of a single head.
    \item On the four LIBERO suites, we compare the score with random selection, evenly spaced selection, the embedding-space cosine score, and the full 32-head first-layer attention in terms of closed-loop task success. At 90\% token removal, the proposed score retains 79.9\% on average (random selection: at most 0.4\%), and the single head matches or exceeds the 32-head attention.
    \item On LIBERO-Object, we combine token selection with per-token PCA compression and evaluate the full grid of dimensions and removal ratios. The advantage of selection persists after compression, and the combination reduces the feature payload by more than two orders of magnitude while keeping the success rate close to that without reduction.
\end{itemize}

\section{Related Work}

\subsection{Split Inference and Intermediate-Feature Compression}

Split inference partitions a large neural network between a device and a server: the device runs the input-side subnetwork and sends its intermediate activation to the server. Since the activation can be larger than the input itself, communication is the central issue, and partition-point optimization~\cite{bakhtiarnia2022dsc}, learned bottleneck compression of the features~\cite{eshratifar2019bottlenet}, and robustness under lossy links~\cite{itahara2022comtune} have been studied. Most of this work targets image classification or object detection with independent inputs, whereas each action of a VLA policy changes its next observation, so communication reduction must be evaluated by the success of a sequential robot task.

\subsection{Vision-Token Reduction}

For Vision Transformers, merging similar patch tokens layer by layer reduces computation (ToMe~\cite{bolya2023tome}). VLMs apply the same idea to vision tokens: LLaVA-PruMerge~\cite{shang2025prumerge} keeps the tokens that the vision encoder attends to and merges the rest, and PyramidDrop~\cite{xing2025pyramiddrop} progressively drops vision tokens inside the LLM according to the attention from the instruction tokens. Pruning has also been proposed for VLA models, using learned selectors or action information~\cite{jiang2025lightvla,pei2025vlaadp,wang2025specprune,yang2025efficientvla}. The goal of these methods is on-device computation; the reduction is performed at LLM layers where attention is available, or with an estimator trained for the policy. In our setting the token budget is imposed by the link before the LLM, so relevance is computed on the robot from the projector output and the instruction alone, and the server-side model is left untouched.

To the best of our knowledge, the only other work that selects the vision tokens to transmit in split VLA inference according to the language instruction is ComVLA~\cite{liu2026comvla}, which was conducted in parallel with ours and posted on arXiv very recently. It shares our idea of using the instruction to decide which vision tokens the robot sends, and sets their number from the channel capacity at every control step. Its tokens are ranked on the robot by a cross-attention between the instruction embeddings and the vision tokens in the embedding space, followed by hard voting, and each token is quantized to INT8. ComVLA thus addresses how many tokens to send, whereas this work addresses which tokens to send and how compactly: relevance is measured in the query/key projection space of a selected first-layer head, and token selection is combined with dimensional compression by PCA. The embedding-space cosine score in our evaluation belongs to the same family as ComVLA's ranking: both compute parameter-free similarities in the embedding space without the LLM's projections, differing in the similarity measure and the aggregation. Its gap to the proposed score at high removal ratios (Sec.~\ref{sec:eval_selection}) suggests that the choice of space matters. Since the proposed score replaces only the ranker, it can be combined with a capacity-aligned token budget such as that of ComVLA.

\section{System Model}
\label{sec:system_model}

\subsection{Split VLA Inference}

\begin{figure}[!t]
\centering
\includegraphics[width=\columnwidth]{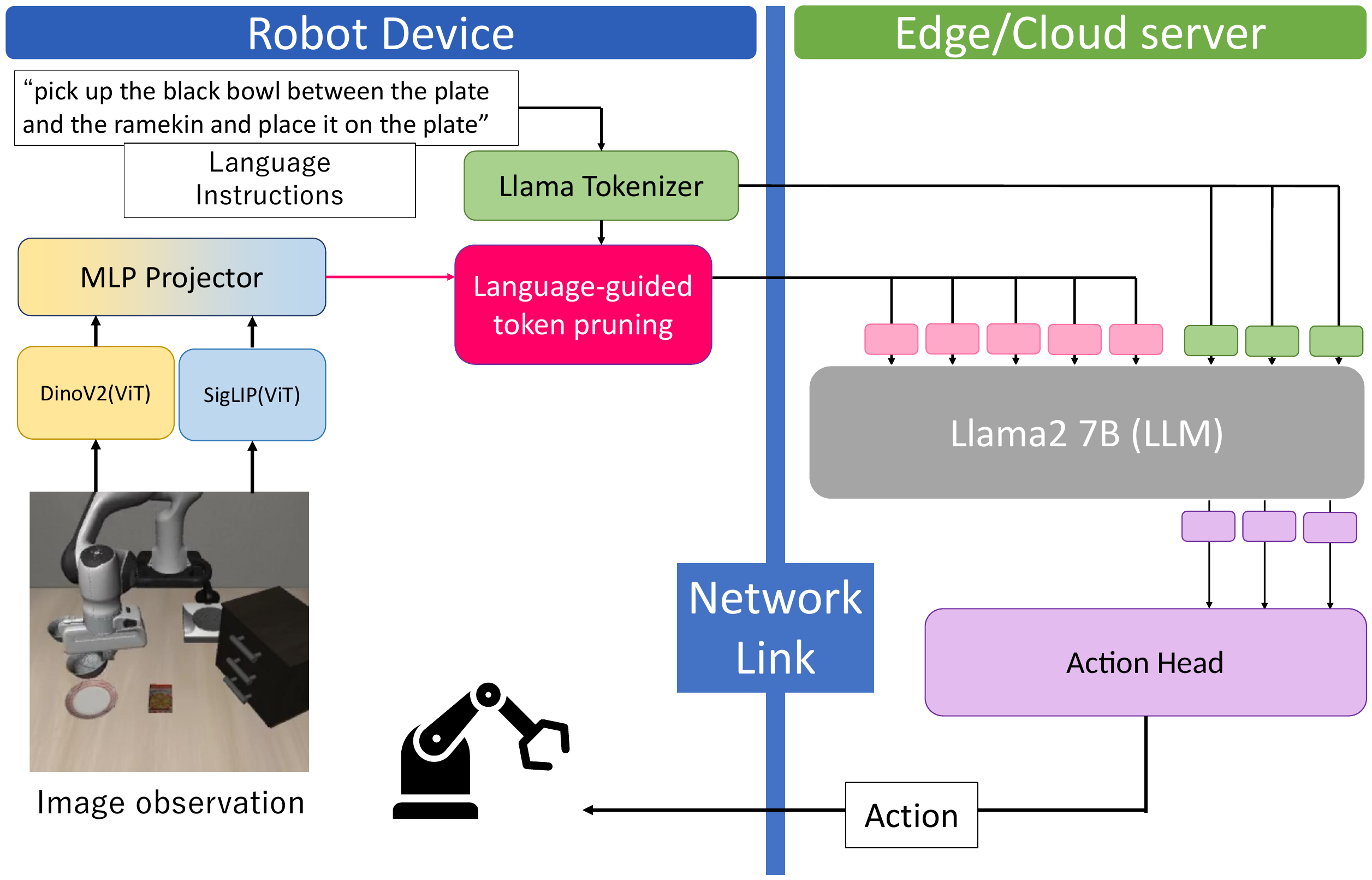}

\caption{Split VLA inference with language-guided vision-token selection. The robot runs the vision encoder (DINOv2 and SigLIP) and the MLP projector, scores the projected vision tokens by their relevance to the language instruction, and transmits only the top-scoring tokens. The server runs the LLM (Llama-2 7B) and the action head on the received tokens and the instruction, and returns the action to the robot.}
\label{fig:framework_overview}
\end{figure}

Fig.~\ref{fig:framework_overview} shows the split. Let $\mathbf{o}_t$ be the visual observation at time step $t$ and $\mathcal{T}$ the language instruction. The robot runs the input-side model $f_{\mathrm{r}}$, consisting of the vision encoder and the projector, and obtains the projected vision tokens
\begin{equation}
\mathbf{X}_t
=
f_{\mathrm{r}}(\mathbf{o}_t)
=
\left[
\mathbf{x}_{t,1},\ldots,\mathbf{x}_{t,N}
\right]^{\mathsf T}
\in\mathbb{R}^{N\times D}.
\label{eq:robot_tokens}
\end{equation}
The server runs the output-side model $f_{\mathrm{s}}$, consisting of the LLM and the action head, and generates an action chunk from the received visual representation and the instruction (the low-dimensional robot state, which is also sent to the server, is omitted from the notation), $\mathbf{a}_t=f_{\mathrm{s}}(\mathbf{X}_t,\mathcal{T})$.

In our evaluation the fixed-camera and wrist-camera images (Fig.~\ref{fig:similarity_visualization}(a)) yield $N=512$ vision tokens (256 per camera) of dimension $D=4096$. With $b$ bytes per element, the uncompressed payload is $B_{\mathrm{org}}=NDb$, i.e., $4{,}194{,}304$ bytes or 4~MiB per inference in bfloat16 ($b=2$). The instruction is sent once per task and its contribution to the traffic is negligible.

\subsection{Communication Model}
\label{sec:comm_model}

The robot and the edge server are connected by a wireless link, and $R$ [bit/s] denotes the uplink rate available to the robot. The policy outputs a chunk of $n_{\mathrm{a}}$ actions per inference, which the robot executes at control frequency $f_{\mathrm{c}}$, so an inference is needed every $T_{\mathrm{c}}=n_{\mathrm{a}}/f_{\mathrm{c}}$. The uplink message of one inference consists of the feature payload of $B$ bytes, the $N$-bit index mask of Sec.~\ref{sec:transmission}, and the robot state; the downlink carries the action chunk. The robot state and the action chunk are low-dimensional vectors and negligible compared with the vision tokens. For the next chunk to arrive before the current one has been executed, the uplink transmission time, the server inference time $T_{\mathrm{s}}$, and the downlink time $T_{\mathrm{d}}$ must satisfy
\begin{equation}
\frac{8B+N}{R}+T_{\mathrm{s}}+T_{\mathrm{d}}\le T_{\mathrm{c}},
\label{eq:latency_constraint}
\end{equation}
which gives the required uplink rate
\begin{equation}
R_{\min}=\frac{8B+N}{T_{\mathrm{c}}-T_{\mathrm{s}}-T_{\mathrm{d}}}.
\label{eq:required_rate}
\end{equation}
Reducing the feature payload by a factor $C$ reduces $R_{\min}$ by nearly the same factor. In our evaluation $n_{\mathrm{a}}=8$ and LIBERO runs at $f_{\mathrm{c}}=20$~Hz, so $T_{\mathrm{c}}=0.4$~s, and the uncompressed payload requires $R_{\min}=84$~Mbit/s even for $T_{\mathrm{s}}=T_{\mathrm{d}}=0$; with $C=128$ this bound becomes $0.66$~Mbit/s.

Our goal is to minimize the feature payload $B$, and hence $R_{\min}$ in Eq.~\eqref{eq:required_rate}, while keeping the task success rate close to that of the uncompressed policy. In the evaluation the link is assumed error-free, and sender and receiver are emulated in a single process. We therefore report the feature payload $B$ and its reduction factor, from which $R_{\min}$ follows by Eq.~\eqref{eq:required_rate}.

\section{Proposed Method}

\subsection{Language-Guided Token Selection}
\label{sec:selection}

Let
\begin{equation}
\mathbf{L}
=
\left[
\mathbf{l}_{1},\ldots,\mathbf{l}_{M}
\right]^{\mathsf T}
\in\mathbb{R}^{M\times D}
\label{eq:language_tokens}
\end{equation}
be the LLM input embeddings of the $M$ language tokens, i.e., the text tokens of the prompt, including the beginning- and end-of-sequence tokens. The instruction is fixed during a task.

Relevance could be measured in the shared embedding space, as in ComVLA (Sec.~\ref{sec:baselines}), but that is not the space in which the LLM itself computes relevance. The first LLM layer relates vision and language through its query and key projections, so we measure similarity there. Let $\mathbf{W}_{Q}^{(h)},\mathbf{W}_{K}^{(h)}\in\mathbb{R}^{d_h\times D}$ be the row blocks of the first-layer query and key projection matrices that belong to head $h$, where $d_h=128$ is the head dimension and $H=32$ is the number of heads. We project both token sets with a single head $h^\star$,
\begin{equation}
\mathbf{q}^{(h)}_{j} = \mathbf{W}_{Q}^{(h)}\mathbf{l}_{j}, \qquad
\mathbf{k}^{(h)}_{t,i} = \mathbf{W}_{K}^{(h)}\mathbf{x}_{t,i},
\label{eq:qk_projection}
\end{equation}
and take the maximum cosine similarity in the projected space as the score:
\begin{equation}
s_{t,i}
=
\max_{1\le j\le M}
\frac{\big(\mathbf{k}^{(h^\star)}_{t,i}\big)^{\mathsf T}\mathbf{q}^{(h^\star)}_{j}}
     {\lVert\mathbf{k}^{(h^\star)}_{t,i}\rVert_2\,\lVert\mathbf{q}^{(h^\star)}_{j}\rVert_2},
\qquad h^\star = 23.
\label{eq:qk_score}
\end{equation}

The projections are applied directly to the projector output and the input embeddings, \emph{without} the decoder's input RMSNorm; with the normalization the 32-head mean of the score becomes anti-correlated with the true attention and selects worse than random (Secs.~\ref{sec:head_selection} and~\ref{sec:eval_selection}). No rotary position embedding is applied either, so $\mathbf{q}^{(h^\star)}_j$ depends only on the instruction. It is computed once per task on the server and sent to the robot ($M d_h$ values), so the robot needs neither the embedding table nor $\mathbf{W}_{Q}^{(h^\star)}$ and stores only the $128\times4096$ key matrix $\mathbf{W}_{K}^{(h^\star)}$. The per-inference cost for two images is dominated by the key projection, about 0.54~GFLOP, i.e., below 0.1\% of the robot-side vision encoder and projector (about 840~GFLOP).

\subsection{Head Selection}
\label{sec:head_selection}

\begin{figure}[!t]
\centering
\includegraphics[width=0.96\columnwidth,height=0.20\textheight,keepaspectratio]{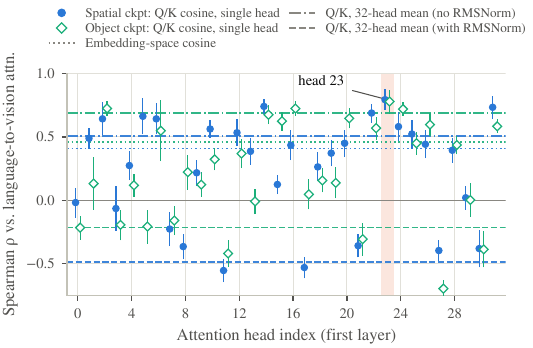}

\caption{Spearman rank correlation between the query/key cosine score of each first-layer head (no input normalization) and the true first-layer language-to-vision attention (averaged over the heads and the language tokens), on 24 held-out observations per checkpoint (LIBERO-Spatial and LIBERO-Object; mean $\pm$ SD). Horizontal lines mark the correlation of the embedding-space cosine score and of the 32-head mean score (cosine similarity averaged over the 32 heads before the maximum over the language tokens; not the mean of the per-head correlations), without and with the input RMSNorm. Head 23 is used throughout.}
\label{fig:head_selection}
\end{figure}

The head is chosen once per model from held-out observations that are not part of the evaluation episodes. For 24 stored projector outputs of each of the LIBERO-Spatial and LIBERO-Object checkpoints, we compute the Spearman rank correlation between each candidate score and the true first-layer attention from the language tokens to the vision tokens (hereafter, the language-to-vision attention). As this reference, the first-layer attention weights from the language tokens to the vision tokens are taken from the forward pass of the policy, i.e., with the input RMSNorm and RoPE, and are averaged over the 32 heads and over the language tokens except the beginning- and end-of-sequence tokens. The reference thus takes the mean over the language tokens, whereas the candidate scores take the maximum (Eq.~\eqref{eq:qk_score}). The criterion is the correlation with attention, not task success.

Fig.~\ref{fig:head_selection} shows the result. The correlation varies widely across heads. On each checkpoint, 9 of the 32 heads are negatively correlated, and 7 of these are common to both checkpoints. Such heads rank the vision tokens opposite to the first-layer attention, whereas only three to four heads per checkpoint exceed a correlation of 0.7. Head 23 has the highest mean correlation on both checkpoints (about 0.8) and exceeds the embedding-space cosine score (Sec.~\ref{sec:baselines}) and the 32-head mean score. Applying the input RMSNorm before the projections makes the 32-head mean score \emph{anti}-correlated with the attention. The cause remains unclear, since the true attention is also computed after the RMSNorm. Although some heads change sign between checkpoints, head 23 ranks highest on both, and we use it without reselection for the Goal and LIBERO-10 checkpoints as well (Sec.~\ref{sec:eval_selection}). For a new backbone, this correlation can be checked from stored observations alone.

\subsection{Selection and Transmission}
\label{sec:transmission}

\begin{figure}[!t]
\centering
\includegraphics[width=0.94\columnwidth,height=0.19\textheight,keepaspectratio]{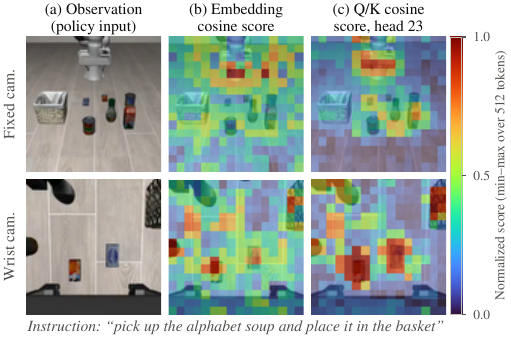}

\caption{Example of language-guided vision-token importance (LIBERO-Object). (a) Policy input, (b) embedding-space cosine score, (c) query/key cosine score of head 23. Scores are mapped back to the token positions of the fixed and wrist cameras (min--max normalized over the 512 tokens).}
\label{fig:similarity_visualization}
\end{figure}

Fig.~\ref{fig:similarity_visualization} shows the spatial distribution of the proposed score and the embedding-space cosine score (Sec.~\ref{sec:baselines}) for one observation. The proposed score concentrates on the regions of the object (alphabet soup) and the target (basket) named in the instruction and assigns lower scores to the background than the embedding-space cosine score. For a token-removal ratio $p$, the number of transmitted tokens is $K=N-\operatorname{round}(pN)$, and the robot selects the $K$ highest-scoring tokens and transmits
\begin{equation}
\mathcal{I}_t
=
\operatorname{TopK}
\left(
\{s_{t,i}\}_{i=1}^{N},K
\right),
\qquad
\widetilde{\mathbf{X}}_t
=
\left[
\mathbf{x}_{t,i}
\right]_{i\in\mathcal{I}_t}.
\label{eq:topk}
\end{equation}
The selection is made jointly over the tokens of both cameras. Using $\mathcal{I}_t$ (an $N$-bit mask), the server places the received tokens back at their original positions and fills the remaining positions with zero vectors, so the length and positional structure of the LLM input are unchanged and the policy needs no modification. The server-side computation is therefore not reduced; the selection targets the uplink payload.

\subsection{Combination with Per-Token Dimensional Compression}
\label{sec:compression}

Token selection reduces the number of transmitted tokens; dimensional compression reduces the size of each token. Each selected token is mapped independently from $D$ to $d<D$ dimensions, $\mathbf{z}_{t,i}=g_{\mathrm{enc}}(\mathbf{x}_{t,i})$; only $\mathbf{z}_{t,i}$ is transmitted, and the reconstruction $\widehat{\mathbf{x}}_{t,i}=g_{\mathrm{dec}}(\mathbf{z}_{t,i})$ is fed to the LLM on the server. The score is computed on the uncompressed tokens, and only the $K$ selected tokens are compressed.

\paragraph{PCA}

We mainly use PCA. Let $\boldsymbol{\mu}\in\mathbb{R}^{D}$ be the mean of the projected vision tokens in the fitting data and $\mathbf{W}_{d}\in\mathbb{R}^{D\times d}$ the matrix of the top-$d$ principal directions; then
\begin{align}
\mathbf{z}_{t,i}
&=
\mathbf{W}_{d}^{\mathsf T}
\left(
\mathbf{x}_{t,i}-\boldsymbol{\mu}
\right),
\label{eq:pca_encode}\\
\widehat{\mathbf{x}}_{t,i}
&=
\mathbf{W}_{d}\mathbf{z}_{t,i}
+\boldsymbol{\mu}.
\label{eq:pca_decode}
\end{align}
We fit $\boldsymbol{\mu}$ and $\mathbf{W}_d$ to the projected tokens of 1{,}000 observations collected on LIBERO-Spatial and use them unchanged for the LIBERO-Object policy, whose projector weights differ.

\paragraph{Per-token autoencoder}

As an alternative we also evaluate a learned per-token autoencoder (AE), whose encoder is a linear map to $d$ dimensions and whose decoder is an MLP with one hidden layer of 2048 units, trained with the mean-squared reconstruction error on the same tokens as the PCA.

\paragraph{Payload}

With removal ratio $p$ and compressed dimension $d$, the transmitted feature payload is $B=(1-p)Ndb$, and the theoretical reduction factor relative to the uncompressed payload $B_{\mathrm{org}}$ is
\begin{equation}
C
=
\frac{B_{\mathrm{org}}}{B}
=
\frac{D}{(1-p)d}.
\label{eq:compression_factor}
\end{equation}
 These are feature quantities; the index mask ($N$ bits, i.e., 64 bytes) and protocol headers are not included.

\section{Evaluation}
\label{sec:eval}

\subsection{Setup}

We use the four LIBERO suites (Spatial, Object, Goal, and LIBERO-10)~\cite{liu2023libero} with the publicly released suite-specific OpenVLA-7B-OFT policies~\cite{kim2024openvla,kim2025oft}. An observation consists of the fixed-camera and wrist-camera images (Fig.~\ref{fig:similarity_visualization}(a)) and the robot state (joint angles and gripper opening); the policy predicts chunks of eight actions that are executed open-loop. Every condition is evaluated from the standard LIBERO initial states over 10 tasks $\times$ 50 trials $=500$ episodes (seed 7), and the metric is the episode-level success rate. Without token reduction the policies succeed in 488, 490, 490, and 477 episodes on Object, Spatial, Goal, and LIBERO-10.

\subsection{Baselines}
\label{sec:baselines}

We compare the proposed score with four baselines, all of which use the same top-$K$ selection and zero filling as the proposed score (Sec.~\ref{sec:transmission}).
\begin{itemize}
    \item \emph{Random selection} removes $N-K$ tokens uniformly at random.
    \item \emph{Evenly spaced selection} removes $\operatorname{round}(pN/2)$ tokens per camera at fixed, evenly spaced raster positions (bin centers, the same for both cameras), so $K$ differs from that of Sec.~\ref{sec:transmission} by at most one. Neither of these two depends on the instruction.
    \item The \emph{embedding-space cosine score}, like ComVLA~\cite{liu2026comvla}, measures the similarity between the instruction and the vision tokens in the embedding space:
    \begin{equation}
    s^{\mathrm{emb}}_{t,i}=\max_{1\le j\le M}\frac{\mathbf{x}_{t,i}^{\mathsf T}\mathbf{l}_{j}}{\lVert\mathbf{x}_{t,i}\rVert_2\lVert\mathbf{l}_{j}\rVert_2}.
    \label{eq:emb_score}
    \end{equation}
    It needs no LLM weights on the robot.
    \item The \emph{32-head attention} ranks the vision tokens by
    \begin{align}
    s^{\mathrm{attn}}_{t,i}&=\max_{1\le j\le M}\frac{1}{H}\sum_{h=1}^{H}\alpha^{(h)}_{t,j,i},
    \label{eq:attention}\\
    \alpha^{(h)}_{t,j,i}&=\mathrm{softmax}_{i}\big(\tilde{\mathbf{q}}^{(h)\mathsf T}_{j}\tilde{\mathbf{k}}^{(h)}_{t,i}/\sqrt{d_h}\big),
    \nonumber
    \end{align}
    where $\tilde{\mathbf{q}}^{(h)}_{j}$ and $\tilde{\mathbf{k}}^{(h)}_{t,i}$ include the input RMSNorm and RoPE, and the softmax is over the vision tokens only. It uses the full first-layer attention and requires the key projections of all 32 heads on the robot.
\end{itemize}
As ablations of the proposed score, Sec.~\ref{sec:eval_selection} also reports the 32-head mean score, i.e., Eq.~\eqref{eq:qk_score} with the cosine similarity averaged over the 32 heads before the maximum over $j$, and the same 32-head mean score with the input RMSNorm applied before the projections (Sec.~\ref{sec:head_selection}), both on Object only.

\subsection{Language-Guided Token Selection on the Four Suites}
\label{sec:eval_selection}

\begin{figure*}[!t]
\centering

\includegraphics[width=0.95\textwidth]{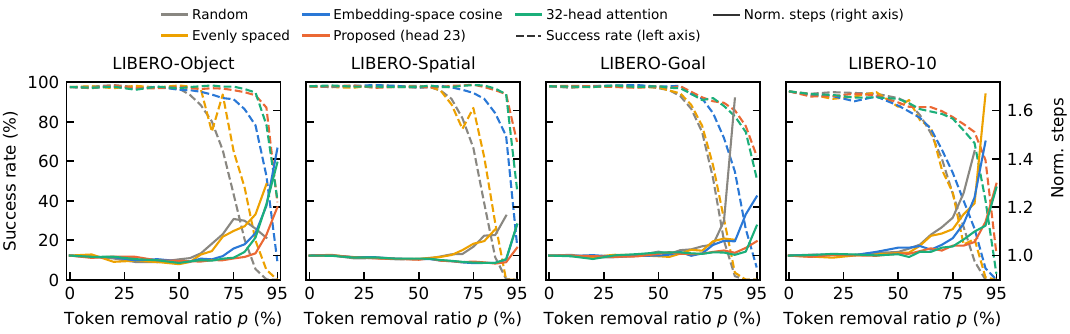}

\caption{Success rate (dashed, left axis) and mean number of steps of successful episodes (solid, right axis, normalized by the value without reduction) versus token-removal ratio, without dimensional compression. Four suites, 500 episodes per point.}
\label{fig:four_suites}
\end{figure*}

Fig.~\ref{fig:four_suites} shows the success rate and the normalized number of steps of successful episodes for the five selection methods without dimensional compression. Up to 50\% removal every method loses little: the policy tolerates missing tokens regardless of which tokens are lost. Beyond 65\% removal, random and evenly spaced selection collapse and reach almost zero at 90\% removal (51 tokens kept). Evenly spaced selection is not monotone in $p$ on Object and Spatial, presumably because its fixed positions can keep a task-relevant region hidden throughout an episode. The two language-guided scores remain high at 75\% removal, but they separate as the ratio increases further. At 90\% removal the success rate of the proposed score is 87.2\%, 94.0\%, 77.8\%, and 60.6\% on Object, Spatial, Goal, and LIBERO-10, respectively, against 52.6\%, 72.8\%, 25.6\%, and 5.8\% for the embedding-space cosine score and at most 0.4\% for random selection. Under random selection the steps of successful episodes (solid lines) grow before the cliff, whereas with the proposed score they stay almost unchanged up to 85\% removal.

The proposed single-head score is comparable to the 32-head attention baseline up to 85\% removal on every suite. At 90\% and 95\% removal, the proposed score is higher at six of the eight points and lower only on Object at 95\% (39.2\% versus 40.8\%); the largest margins are on LIBERO-10 at 90\% (60.6\% versus 40.2\%) and on Spatial at 95\% (69.8\% versus 45.8\%). The 32-head mean of the proposed score (Object only) is comparable to head 23 up to 90\% removal and higher only at 95\% (48.4\% versus 39.2\%). In contrast, the 32-head mean score with the input RMSNorm, which was anti-correlated in Sec.~\ref{sec:head_selection}, already falls far below random selection at 50\% removal on Object.

\subsection{Combining Token Selection with Dimensional Compression}
\label{sec:eval_joint}

\begin{figure}[!t]
\centering

\includegraphics[width=0.92\columnwidth]{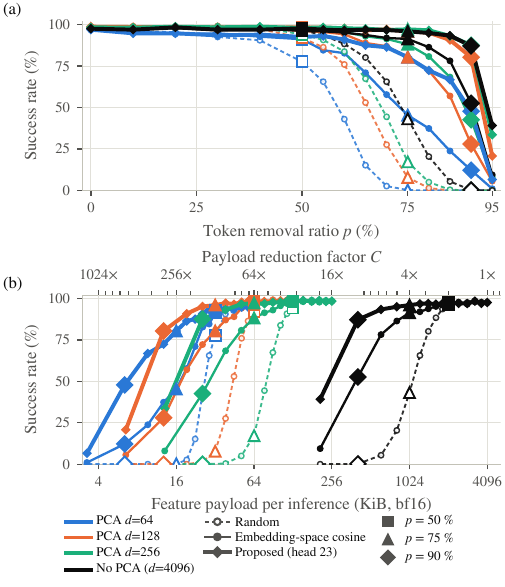}

\caption{Token selection combined with PCA compression on LIBERO-Object. (a) Success versus removal ratio $p$ for each PCA dimension $d$; (b) the same points versus the feature payload ($B$ of Sec.~\ref{sec:compression}, bfloat16); each line runs from $p=0$ at the right end to $p=0.95$ at the left end, and the top axis gives the reduction factor $C$. 500 episodes per point.}
\label{fig:pca_grid}
\end{figure}

On LIBERO-Object we evaluated the full grid $d\in\{64,128,256,512,1024\}$ and $p\in\{0,0.1,\ldots,0.5,0.55,\ldots,0.95\}$ for the three selection methods with 500 episodes per cell. Fig.~\ref{fig:pca_grid} shows $d\in\{64,128,256\}$ and no compression. Without token removal, PCA alone reaches 98.8\% success at $d=128$ ($32\times$) and 97.0\% at $d=64$ ($64\times$), i.e., it is nearly lossless. With removal, the ranking of the three methods is the same at every dimension: the proposed score is at least as good as the embedding-space cosine score in every cell, and both language-guided scores are far above random at high removal ratios.

Three observations follow from Fig.~\ref{fig:pca_grid}. First, the advantage of language-guided selection survives compression and grows with the removal ratio: at $d=128$ the proposed score, the embedding-space cosine score, and random selection reach 98.4\%, 96.2\%, and 92.0\% at 50\% removal ($64\times$), 96.0\%, 80.4\%, and 7.8\% at 75\% ($128\times$), and 80.4\%, 28.0\%, and 0\% at 90\% ($320\times$). Second, compression to $d=256$ causes no measurable loss for the proposed score even at high removal ratios (87.6\% at 90\% removal, $160\times$, versus 87.2\% without compression); a loss appears only at $d\le128$. Third, at equal payload ($64\times$), combining $d=128$ with 50\% removal gives 98.4\% with the proposed score, compared with 97.0\% for $d=64$ alone, whereas the same combination gives 96.2\% and 92.0\% with the embedding-space cosine score and random selection. The first two differences are within the standard error of a difference between two conditions (up to 3.2 percentage points), so we only conclude that, with the proposed score, token removal can replace part of the dimensional compression without a measurable loss. Fig.~\ref{fig:pca_grid}(b) also shows that the success rate at a given payload depends on how the payload is divided between the PCA dimension and the number of tokens; with the proposed score, setting the two jointly is comparable to or better than either alone at every evaluated payload. With the per-token AE ($d=128$) instead of PCA, the proposed score reaches 97.6\%, 95.2\%, and 72.6\% at 50\%, 75\%, and 90\% removal and the embedding-space cosine score 96.4\%, 75.0\%, and 24.2\%; selection thus also works with a learned compressor.

\subsection{Limitations}
\label{sec:limitations}

Each point is the success rate over 500 episodes from distinct initial states, so differences of a few percentage points are within the binomial standard error (at most 2.2 percentage points). The link is also assumed error-free. At high removal ratios only a few highly ranked tokens are transmitted, and losing some of them may degrade task success more than losing the same fraction of all tokens. Selecting the removal ratio with the channel error rate taken into account, e.g., retaining more tokens as redundancy on poor channels, is a direction for future work.

\section{Conclusion}

This paper addressed the uplink traffic of split VLA inference with language-guided vision-token selection and proposed a training-free relevance score computed in the query/key projection space of the first LLM layer. On the four LIBERO suites, the score retained an average success rate of 79.9\% at 90\% token removal, far above the embedding-space cosine score and random selection. Using only the head most correlated with the language-to-vision attention kept the robot-side projection to a single head while matching or exceeding the 32-head attention. The selection can be applied together with per-token PCA compression, and on LIBERO-Object their combination kept the success rate close to that without reduction under a payload reduction of more than two orders of magnitude. Future work includes selecting the removal ratio with the channel error rate taken into account and evaluation over physical wireless links.

\bibliographystyle{IEEEtran}

\bibliography{references}

\end{document}